%% file: main.tex
\documentclass[10pt,twocolumn,letterpaper]{article}
\usepackage{iftex}\ifPDFTeX\pdfoutput=1\fi
\usepackage{preprint}
\usepackage{multirow,tabularx,array,adjustbox}
\definecolor{linkblue}{rgb}{0.21,0.49,0.74}
\usepackage[breaklinks,colorlinks,allcolors=linkblue]{hyperref}
\AtBeginDocument{%
  \expandafter\gdef\csname r@sec:supp_implementation\endcsname
    {{A}{}{Implementation Details}{}{}}%
  \expandafter\gdef\csname r@sec:supp_implementation@cref\endcsname
    {{[appendix][1][2147483647]A}{[1][1][]}{}{}{}}%
}
\hypersetup{pdftitle={CatchAnything: Fast Tracking Meets Sparse Memory-Guided MLLM Grounding for Vision-Language Tracking},pdfauthor={Jiawen Wen, Shuo Rong, Tianran Zhang, Shihao Wang, Penglei Sun, Wenxuan Song, Zhuoning Guo, Zhihao WEI, Henghua Zhang, Haoang Li, Xiaowen Chu}}
\title{CatchAnything: Fast Tracking Meets Sparse Memory-Guided MLLM
Grounding for Vision-Language Tracking}
\author{%
{\normalsize Jiawen Wen$^{1}$\quad Shuo Rong$^{1}$\quad Tianran Zhang$^{1}$\quad Shihao Wang$^{2}$\quad Penglei Sun$^{1}$\par}
\vspace{4pt}
{\normalsize Wenxuan Song$^{1}$\quad Zhuoning Guo$^{1}$\quad Zhihao WEI$^{3,4}$\quad Henghua Zhang$^{3,5}$\quad Haoang Li$^{1}$\quad Xiaowen Chu$^{1}$\par}
\vspace{8pt}
{\small $^{1}$The Hong Kong University of Science and Technology (Guangzhou)\par
$^{2}$The Hong Kong Polytechnic University\quad $^{3}$Baidu, Inc.\par
$^{4}$The Hong Kong University of Science and Technology\par
$^{5}$University of Science and Technology of China\par}
\vspace{8pt}
{\normalsize Project Page: \url{https://jeffry-wen.github.io/CatchAnything/}\par}}
\begin{document}
\maketitle

\input{sec/0_abstract}

\input{sec/1_intro}

\input{sec/2_realted_work}

\input{sec/3_method}

\input{sec/4_experiments}

\input{sec/5_conclusion}
\input{sec/llm_statement}
{
    \small
    \bibliographystyle{ieeenat_fullname}
    \bibliography{main}
}

\end{document}

%% file: sec/0_abstract.tex
\begin{abstract}
Achieving cross-domain generalization without sacrificing real-time efficiency remains a formidable challenge in vision-language tracking (VLT). The core bottleneck lies in reconciling open-world semantic understanding with high-frequency visual localization. To overcome this, we present CatchAnything, an asynchronous framework coupling continuous local tracking with sparse, memory-guided MLLM grounding. Such asynchronous collaboration introduces two challenges: maintaining instance continuity and temporal continuity. To address instance continuity, a Hierarchical Memory Bank preserves diverse long-term appearances and reliable short-term observations. Our Context-Aware Memory Encoder (CAME) utilizes memory identity information to compress historical evidence into only 48 memory tokens. To maintain temporal continuity, an asynchronous catch-up mechanism utilizes the instant memory within the memory bank to propagate delayed predictions to the current frame. Extensive evaluations across seven benchmarks demonstrate that CatchAnything establishes a state-of-the-art trade-off between tracking accuracy and real-time efficiency, alongside robust zero-shot generalization.

\end{abstract}

%% file: sec/1_intro.tex
\section{Introduction}
\begin{figure}[t]
    \centering
    \includegraphics[width=\linewidth]{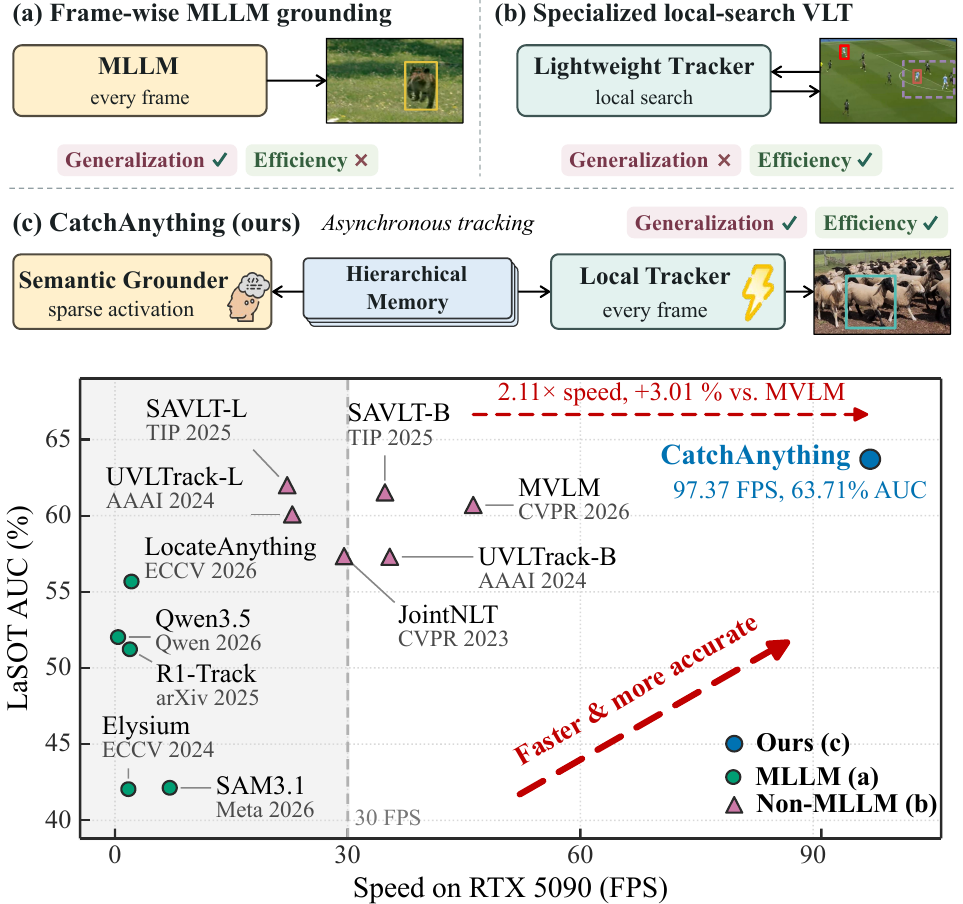}
    \caption{\textbf{Motivation and accuracy--speed comparison.}
    (a) Frame-wise MLLMs are flexible but slow. 
    (b) Specialized VLT is efficient but lacks global recovery. 
    (c) CatchAnything couples local tracking with sparse grounding via asynchronous memory, achieving state-of-the-art accuracy and speed on LaSOT.}
    \label{fig:ab_fig}
\end{figure}

Bounding box-free vision-language tracking (VLT) aims to continuously localize a target specified by natural language without relying on an initial ground-truth bounding box. For instance, in interactive sports filming, a camera may follow ``the player initially controlling the ball.'' After a pass or occlusion, however, other players may share similar appearances or satisfy the same semantic description. Thus, bounding box-free tracking must preserve the identity of the originally designated instance rather than repeatedly grounding the description independently.

As illustrated in \Cref{fig:ab_fig}(a,b), existing approaches offer complementary strengths but exhibit a fundamental conflict between deep semantic understanding and continuous visual localization. General-purpose MLLMs provide flexible semantic understanding and open-vocabulary grounding~\cite{peng2024grounding,wang2024elysium,wang2025vptracker}. However, frequent MLLM inference introduces substantial latency and severely disrupts the high-frequency trajectory modeling essential for visual tracking. In contrast, specialized VLT methods exploit efficient multimodal representations and temporal adaptation~\cite{feng2024memvlt,liu2025mambavlt,ma2024unifying,Shao_2024_CVPR,11284903} to maintain high-frequency target correspondence, but inherently lack the global semantic reasoning required to recover from severe occlusions~\cite{Park_2026_CVPR}. This raises a fundamental question: \emph{How can we utilize MLLM grounding for robust localization without bottlenecking continuous tracking?}

A promising strategy is to perform semantic grounding sparsely and asynchronously while a lightweight tracker continuously processes incoming frames. However, this decoupled execution creates two distinct continuity challenges. First, \textbf{instance continuity} requires grounding results obtained at different times to refer to the same physical target despite appearance changes and distractors, reflecting the classic object correspondence problem~\cite{kahneman1992reviewing,hollingworth2009object}. Historical observations provide identity cues, but naively appending visual history overwhelms the MLLM context and introduces severe distractors~\cite{Zhou_2024_CVPR,Videnovic_2025_CVPR}, while extensive history extraction increases computational overhead~\cite{Shu_2025_CVPR}. Second, \textbf{temporal continuity} arises when grounding results for an earlier frame arrive after the tracking state has already advanced~\cite{1039398,challa2003bayesian}. These processing delays cause a spatial misalignment between the outdated MLLM correction and the current target state. Directly applying such delayed predictions risks disrupting ongoing tracking, whereas synchronous inference stalls the real-time tracking process. Addressing both discontinuities therefore requires compact, reliable target memory and temporally aligned semantic correction.

To this end, we propose \textbf{CatchAnything}, a memory-guided
asynchronous framework comprising a Local Tracker, a Hierarchical
Memory Bank, and a Semantic Grounder, as shown in
\Cref{fig:ab_fig}(c).
For instance continuity, the Hierarchical Memory Bank
maintains reliable and representative historical target
observations. Our Context-Aware Memory Encoder (CAME) compresses these
observations into 48 memory tokens, which are directly
concatenated with image and language tokens for
history-conditioned localization in the 3B Semantic Grounder,
while an auxiliary Late Memory Bridge provides additional
geometric and target-presence supervision during training. For temporal continuity, a lightweight catch-up procedure utilizes an instant memory buffer to realign delayed asynchronous predictions. This propagated correction is adopted only when local tracking confidence drops, seamlessly recovering the trajectory without ever blocking the high-frequency local tracker. As shown in \Cref{fig:ab_fig}, CatchAnything significantly outperforms recent baselines in both localization accuracy and tracking efficiency.

Our main contributions are summarized as follows:
\begin{itemize}
    \item We propose CatchAnything, a highly efficient asynchronous VLT framework that decouples heavy semantics and leverages sparse activation to utilize only 0.31B parameters during high-frequency tracking.
    
    \item We explicitly resolve temporal and instance discontinuities. A bounded catch-up mechanism realigns spatial mismatches caused by processing delays, while a Hierarchical Memory Bank and CAME compress target history into 48 tokens to provide compact, identity-focused semantic guidance.
    
    \item We develop a memory-guided 3B Semantic Grounder jointly optimized across four distinct vision-language tasks on a 4M-sample corpus. It seamlessly integrates historical visual semantics while preserving strong open-vocabulary zero-shot generalization.
    
    \item Extensive experiments across seven benchmarks demonstrate a state-of-the-art balance between tracking accuracy and tracking efficiency. Furthermore, our dual-GPU TensorRT variant achieves over 200 FPS with minimal accuracy drops, validating the framework's exceptional hardware scalability.
\end{itemize}

%% file: sec/2_realted_work.tex
\section{Related Work}
\label{sec:Related_Work}
\subsection{Vision-Language Tracking}

Vision-language tracking (VLT) has evolved from separate
grounding and tracking in GTI~\cite{9261416} to unified
frameworks including JointNLT~\cite{Zhou_2023_CVPR},
UVLTrack~\cite{ma2024unifying}, and
UniSOT~\cite{ma2025unisot}.
To handle appearance variations, specialized trackers
explore context decoupling~\cite{Ma_2023_ICCV},
visual memory and adaptive queries in OVLM and
QueryNLT~\cite{10149530,Shao_2024_CVPR},
memory prompts in MemVLT~\cite{feng2024memvlt},
and evolving states in MambaVLT~\cite{liu2025mambavlt}.
Others adapt language representations
~\cite{Li_2025_CVPR,11284903,yin2026utptrack},
coordinate grounding and tracking
~\cite{Li_2022_CVPR,mao2025swiss,Park_2026_CVPR},
or learn directly from language, as in
SVLTrack~\cite{zheng2026learning}.
Notably, MVLM enables confidence guided global recovery.
Despite their efficiency, these methods primarily rely on
specialized representations rather than general MLLM grounding.

MLLMs and vision foundation models offer flexible semantic
grounding~\cite{peng2024grounding,you2024ferret,liu2024grounding,
bai2025qwen3,sun2026memory,carion2026sam},
with LocateAnything~\cite{wang2026locateanything}
improving box decoding efficiency.
Their tracking applications include language refinement
~\cite{sun2024chattracker,wang2025reasoningtrack},
semantic verification~\cite{shen2026msrtrack},
and referring multi-object tracking~\cite{lu2026storm}.
VPTracker~\cite{wang2025vptracker} and
R1-Track~\cite{wang2025r1} further explore direct
MLLM localization, while Tracker-LLM~\cite{11519166}
introduces asynchronous reasoning with memory.
Nevertheless, continuous MLLM inference incurs substantial latency, and naively appending visual history to maintain instance continuity drastically inflates context length. Unlike these heavy-context paradigms, CatchAnything resolves this dilemma by compressing historical observations into merely 48 memory tokens, enabling sparse, instance-aware grounding without per-frame MLLM inference.

\begin{figure*}[!t]
    \centering
    \vspace{-2mm}
    \includegraphics[width=\textwidth]{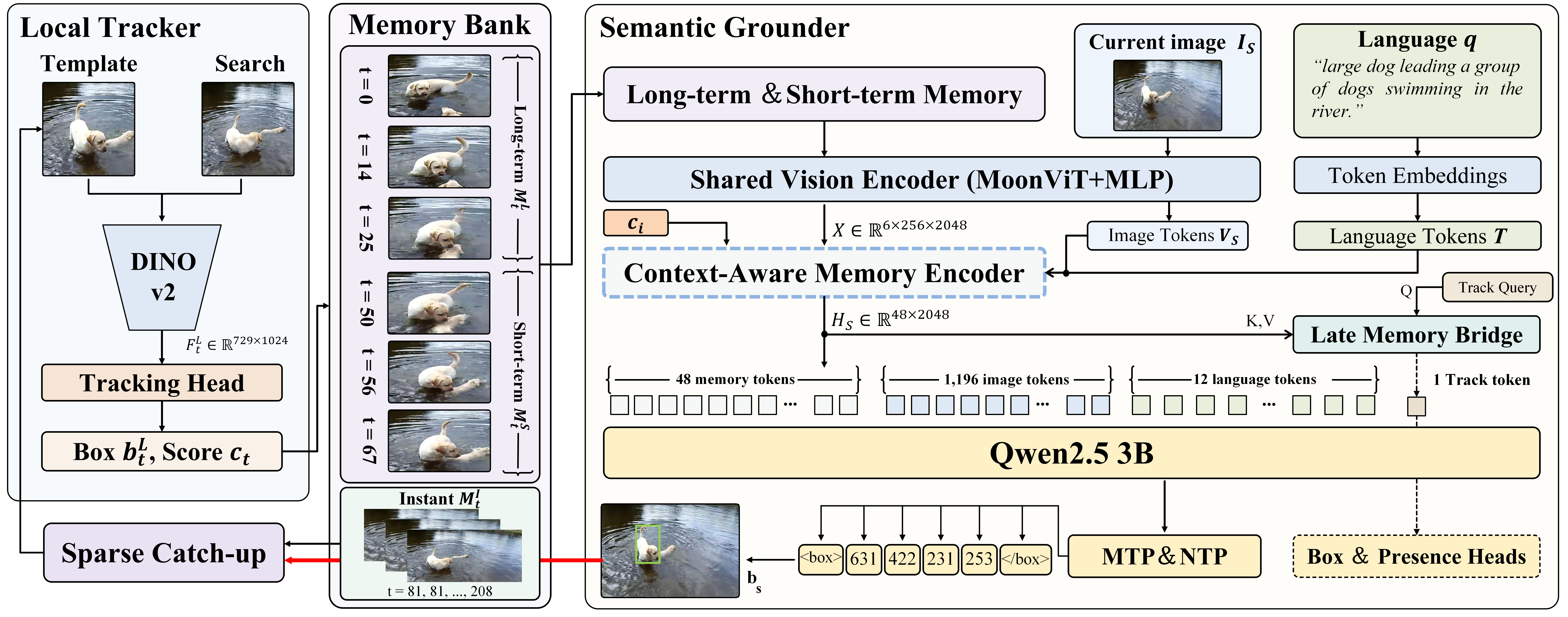}
    \caption{\textbf{Overall architecture of CatchAnything.}
    The Local Tracker performs continuous localization,
    while the Hierarchical Memory Bank supports sparse
    memory-guided semantic grounding.
    Delayed grounding predictions are propagated to the
    current frame through asynchronous sparse catch-up.}
    \label{fig:framework}
    \vspace{-2mm}
\end{figure*}

\subsection{Target Memory and Asynchronous Tracking}

Historical information supports target adaptation in
HIPTrack~\cite{Cai_2024_CVPR},
QueryNLT~\cite{Shao_2024_CVPR}, and
MemVLT~\cite{feng2024memvlt}.
These methods exploit historical prompts, temporal
visual references, and adaptive memory to enhance
tracking representations.
Other approaches investigate bounded and distractor-aware
updates~\cite{Zhou_2024_CVPR,Videnovic_2025_CVPR},
quality-diversity selection~\cite{yin2026utptrack},
and efficient historical representations
~\cite{wang2024elysium,Feng_2025_ICCV,Zhou_2025_CVPR}.
Learned-query compression is also explored in
Flamingo~\cite{alayrac2022flamingo} and
BLIP-2~\cite{li2023blip}.
Building on these principles, CAME encodes target histories with region, role, and temporal attributes for confidence-biased retrieval and fusion. Rather than merely enhancing local prompts, this 48-token history directly conditions the MLLM Grounder as input tokens, while a Late Memory Bridge provides auxiliary supervision during training, ensuring instance continuity during sparse grounding.

Asynchronous tracking also has established precedents.
PTAV~\cite{Fan_2017_ICCV} combines parallel tracking
with intermittent verification and traceback correction,
while temporal chasing~\cite{liu2024spatial}
compensates for delayed initialization.
MSRTrack~\cite{shen2026msrtrack} introduces sparse
asynchronous semantic feedback, and
Tracker-LLM~\cite{11519166} combines MLLM reasoning
with asynchronous spatiotemporal memory.
These works demonstrate the value of decoupling
expensive semantic processing from continuous tracking.
CatchAnything focuses on history-conditioned grounding during bounding box-free tracking. Delayed predictions spawn an auxiliary trajectory across sampled frames from an instant buffer, which is adopted only under low local confidence to avoid main-thread rewinds. By decoupling identity memory from temporal replay, it jointly ensures instance continuity and time-aligned asynchronous correction.

%% file: sec/3_method.tex
\section{Method}
\label{sec:method}

\subsection{Problem Formulation and Overview}
\label{sec:overall}

\noindent\textbf{Problem Formulation.}
Given a video sequence $\mathcal{V}=\{I_t\}_{t=1}^{N}$
and a natural language description $q$ specifying the target,
language-only vision-language tracking (VLT) aims to
continuously predict the target bounding box
$\hat{\mathbf{b}}_t\in\mathbb{R}^{4}$ without an initial
ground-truth bounding box. Formally,
\begin{equation}
    \hat{\mathbf{b}}_t
    = \mathcal{F}_{\Theta}(I_{1:t},q),
    \quad t=1,\ldots,N,
    \label{eq:task}
\end{equation}
where $\mathcal{F}_{\Theta}$ denotes the online tracking
system and $I_{1:t}$ represents all observed frames up to
time $t$. The key challenges are maintaining the identity of the
language-specified instance under appearance changes and
distractors, and aligning delayed semantic corrections
with continuous online tracking.

\begin{figure}[!b]
    \centering
    \vspace{-2mm}
    \includegraphics[
        width=0.95\linewidth,
        height=0.3\textwidth
    ]{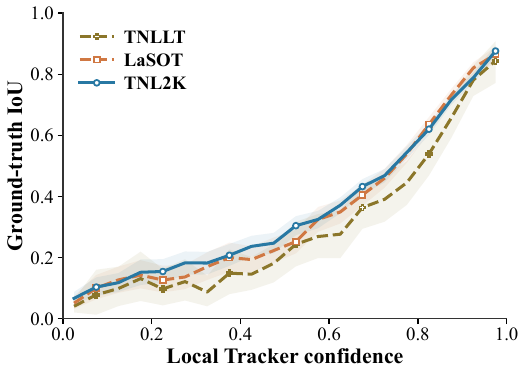}
\caption{\textbf{Correlation between tracking confidence and IoU.} The trend exhibits a clear correlation between the two metrics.}
    \label{fig:confidence_iou}
    \vspace{-4mm}
\end{figure}

\noindent\textbf{The Architecture.} As illustrated in \Cref{fig:framework}, CatchAnything consists of three synergistic components: a Local Tracker $\mathcal{L}_{\theta}$, a Hierarchical Memory Bank $\mathcal{M}$, and a Semantic Grounder $\mathcal{G}_{\phi}$. The \textit{Local Tracker} $\mathcal{L}_{\theta}$ (DINOv2~\cite{oquab2023dinov2} with an MLP head~\cite{rumelhart1986learning}) rapidly predicts the target bounding box $\mathbf{b}_t^{L}$ and a tracking confidence $c_t$. As pilot studies exhibit a clear correlation between $c_t$ and ground-truth IoU (Fig.~\ref{fig:confidence_iou}), $c_t$ serves as a reliable metric for memory admission and confidence-gated asynchronous correction.

To bridge continuous localization with semantic reasoning, the \textit{Hierarchical Memory Bank} $\mathcal{M}_t = \{\mathcal{M}_t^{L}, \mathcal{M}_t^{S}, \mathcal{M}_t^{I}\}$ maintains diverse historical variations ($\mathcal{M}_t^{L}$), recent high-confidence observations ($\mathcal{M}_t^{S}$ coupled with $c_t$), and a continuous frame buffer for asynchronous catch-up ($\mathcal{M}_t^{I}$). Finally, the \textit{Semantic Grounder} $\mathcal{G}_{\phi}$ integrates a Context-Aware Memory Encoder (CAME), modality-specific encoders (MoonViT~\cite{team2025kimi}), and a Qwen2.5-3B~\cite{qwen2025qwen25technicalreport} backbone initialized from LocateAnything~\cite{wang2026locateanything} for language-only initialization and memory-conditioned global localization. We next detail the asynchronous tracking pipeline (\Cref{tracking_pipeline}), the Hierarchical Memory Bank (\Cref{sec:hierarchical_memory}), and the memory-guided Semantic Grounder (\Cref{sec:semantic_grounder}), which together address temporal and instance continuity.

\subsection{Asynchronous tracking pipeline}
\label{tracking_pipeline}
CatchAnything initializes the target using the Semantic Grounder without historical memory:
\begin{equation}
    \hat{\mathbf{b}}_1 = \mathcal{G}_{\phi}(I_1, q, \varnothing), \quad Z_1 = \operatorname{Crop}(I_1, \hat{\mathbf{b}}_1),
    \label{eq:init}
\end{equation}
where $Z_1$ is the target template. The Local Tracker performs continuous localization:
\begin{equation}
    (\mathbf{b}_t^{L}, c_t) = \mathcal{L}_{\theta} \left( Z_{t-1}, \mathcal{R}(I_t, \hat{\mathbf{b}}_{t-1}) \right),
    \label{eq:local}
\end{equation}
where $\mathcal{R}(\cdot)$ extracts the search region, $\mathbf{b}_t^{L}$ is the predicted box, and $c_t$ is the confidence. The template remains unchanged during local tracking and is updated only upon an accepted semantic handover. Reliable observations update $\mathcal{M}_t^{L}$ and $\mathcal{M}_t^{S}$, while incoming frames buffer in $\mathcal{M}_t^{I}$.

Asynchronously triggered at intervals $T_g$ on a source frame $I_s$, CAME compresses the history into $\mathbf{H}_s \in \mathbb{R}^{48 \times D}$ to condition the global prediction:
\begin{equation}
\begin{aligned}
    \mathbf{H}_s &= \operatorname{CAME}(\mathcal{M}_s^{L}, \mathcal{M}_s^{S}, I_s, q), \\
    \mathbf{b}_s^{G} &= \mathcal{G}_{\phi}(I_s, q, \mathbf{H}_s).
\end{aligned}
\label{eq:grounding}
\end{equation}

Because $\mathcal{L}_{\theta}$ continues processing during semantic inference, $\mathbf{b}_s^{G}$ corresponds to a past frame upon arrival at current frame $t$. To bridge this latency, an auxiliary tracker re-initializes from $\mathbf{b}_s^{G}$ and recursively applies $\mathcal{L}_{\theta}$ across a sparse instant memory subset $\mathcal{M}_t^{I}$ to catch up:
\begin{equation}
    \tilde{\mathbf{b}}_t^{G} = \operatorname{Rollout}_{\mathcal{L}_{\theta}} \left( \mathbf{b}_s^{G}, \{I_{\tau}\}_{\tau\in\Omega_{s:t}} \right),
    \label{eq:catchup}
\end{equation}
where $\Omega_{s:t} \subseteq \{s+1, \ldots, t\}$. To ensure bounded computational overhead, $\Omega_{s:t}$
is uniformly sampled with at most $K=10$ rollout steps,
i.e., $|\Omega_{s:t}|=\min(t-s,K)$.
The instant memory maintains a sliding window of $B=128$ frames. Delayed grounding is discarded if $t-s > B$. Otherwise, we directly reinitialize the advancing main tracker without exact synchronization, as its search region naturally absorbs the slight temporal gap at handover to ensure stable recovery (\Cref{fig:qualitative_comparison}). To avoid disrupting successful tracking, the main thread adopts the propagated candidate $\tilde{\mathbf{b}}_t^{G}$ to re-initialize template $Z_t$ only if the concurrent local confidence $c_t$ falls below a reliability threshold $\theta_c$(0.6). Otherwise, it retains $\mathbf{b}_t^{L}$.

\subsection{Hierarchical Memory Bank}
\label{sec:hierarchical_memory}

To overcome instance discontinuity, we introduce a Hierarchical Memory Bank $\mathcal{M}_t = \{\mathcal{M}_t^{L}, \mathcal{M}_t^{S}, \mathcal{M}_t^{I}\}$ to optimally balance drift-free \textit{target consistency} with comprehensive \textit{appearance coverage}. Each candidate observation is represented as a tuple $m_\tau = (\tau, I_\tau, \mathbf{b}_\tau^{L}, c_\tau, \mathbf{f}_\tau)$, where $\mathbf{f}_\tau$ is the visual feature extracted by the Local Tracker.

\noindent\textbf{Coverage-Driven Long-Term Memory.}
The long-term bank $\mathcal{M}_t^{L} = \{M_1, M_2, M_3\}$ preserves the initial target anchor ($M_1$) and representative historical variations (adaptive slots $\mathcal{P} = \{M_2, M_3\}$). To dynamically update $\mathcal{P}$ using observations evicted from $\mathcal{M}_t^{S}$, we maintain a historical pool $\mathcal{U}_t$ of past evicted descriptors and maximize a coverage metric:
\begin{equation}
    C(\mathcal{P}; \mathcal{U}_t) = \frac{1}{|\mathcal{U}_t|} \sum_{\mathbf{r} \in \mathcal{U}_t} \max_{M \in \mathcal{P}} \operatorname{sim}(\mathbf{r}, \mathbf{f}(M)).
    \label{eq:coverage}
\end{equation}
To avoid redundancy, empty or stale slots from previous template epochs are replaced first. Otherwise, a newly evicted observation replaces an existing slot only if it strictly yields a coverage gain $\Delta C > \epsilon$ ($\epsilon=0.01$) within the same epoch.

\noindent\textbf{Short-Term and Instant Memory.}
To strictly enforce target consistency, the short-term bank $\mathcal{M}_t^{S}$ admits observations into a compact FIFO queue only if local tracking confidence remains sustained over a brief window $\Omega_t$, dynamically gated by $g_t = \mathbf{1}[\min_{\tau \in \Omega_t} c_\tau \geq \eta]$. Short-term memory admits observations only if confidence remains above $\eta=0.8$ throughout the three-frame window $\Omega_t=\{t-2,t-1,t\}$. Conversely, the instant memory $\mathcal{M}_t^{I}$ bypasses confidence filtering to maintain a continuous sliding window of recent frames, defined as $\mathcal{M}_t^{I} = \{I_\tau\}_{\tau=\max(1,t-B+1)}^{t}$ (with buffer size $B=128$). This unconstrained buffer explicitly provides the intermediate frames necessary to propagate delayed semantic predictions to the current time, discarding the correction only if the required historical interval exceeds the available buffer.

\subsection{Memory-Guided Semantic Grounder}
\label{sec:semantic_grounder}

Built upon LocateAnything~\cite{wang2026locateanything},
our Semantic Grounder conditions localization on the current
frame $I_s$, target description $q$, and historical observations ($\mathcal{M}_s^{L}$ and $\mathcal{M}_s^{S}$).
CAME encodes the selected memory slots into 48 tokens
$\mathbf{H}_s$, which are concatenated with the image
and language tokens as input to the LLM backbone.

For auxiliary supervision, a Late Memory Bridge updates
the \texttt{<TRACK\_QUERY>} embedding through
cross-attention to $\mathbf{H}_s$ before the LLM backbone.
Its final hidden state $\mathbf{h}_s$ is projected
to continuous box coordinates and a target presence
probability $\hat{p}$.

Training jointly optimizes the native NTP and MTP
objectives~\cite{wang2026locateanything,gloeckle2024better}
with auxiliary geometric and presence losses.
At inference, bounding boxes are obtained exclusively
through generative decoding, prioritizing parallel MTP
prediction and falling back to NTP when MTP fails.
Neither auxiliary prediction head is used during inference.

The geometric losses ($\mathcal{L}_{\ell_1}$ and
$\mathcal{L}_{\rm GIoU}$) follow standard bounding box
regression~\cite{Rezatofighi_2019_CVPR,carion2020end}. To supervise target presence, we adopt a class-weighted
Binary Cross-Entropy (BCE) loss~\cite{lin2017focal},
assigning twice the weight to absent-target samples
as to present-target samples. The total training objective is:
\begin{equation}
\begin{aligned}
    \mathcal{L} ={}&
    \mathcal{L}_{\rm NTP} + \mathcal{L}_{\rm MTP}
    + 0.25\,\mathcal{L}_{\ell_1} \\
    &+ 0.25\,\mathcal{L}_{\rm GIoU}
    + 0.5\,\mathcal{L}_{\rm pres}.
\end{aligned}
\end{equation}
The auxiliary objectives provide geometric and
presence supervision complementary to generative training.

\subsubsection{Context-Aware Memory Encoder (CAME)}
\label{sec:came}

\begin{figure}[ht!]
    \centering
    \includegraphics[width=1\linewidth]{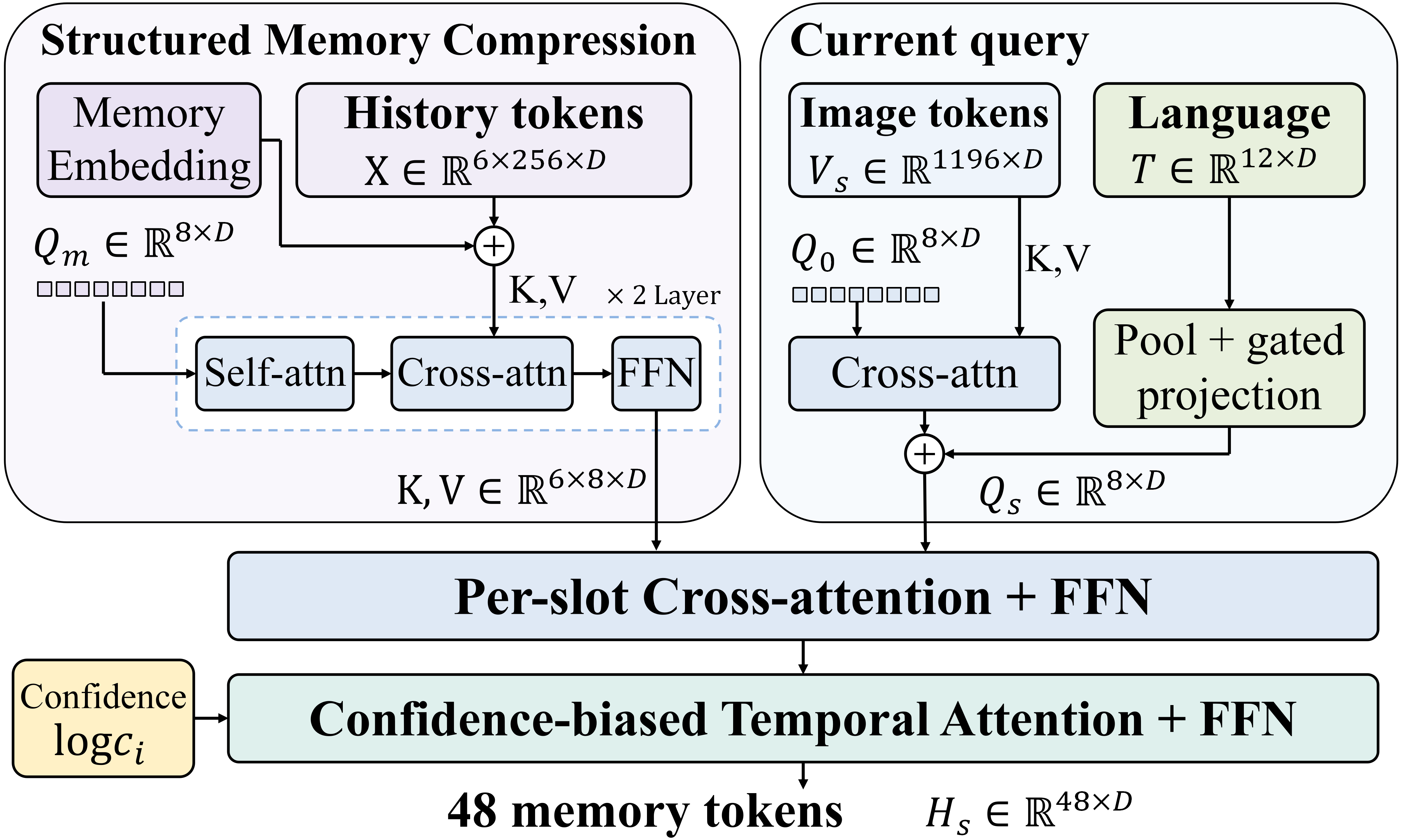}
    \caption{\textbf{The structure of the CAME}}
    \label{fig:memencoder}
    \vspace{-2mm}
\end{figure}

As illustrated in Fig.~\ref{fig:memencoder}, CAME integrates historical observations with the current context through two core designs. First, it injects multi-dimensional historical priors by explicitly modeling the spatial boundaries, physical roles, and temporal distances of past states. Second, it employs the language-modulated current visual state as a dynamic query for slot-wise cross-attention. This adaptively extracts only historical features relevant to the current context, avoiding blind aggregation. Finally, the retrieved states are fused via a confidence-biased prior.

\noindent\textbf{Structured Memory Compression.}
For each valid memory slot $i$ with an age offset $\Delta_i = s - \tau_i$, the shared vision encoder extracts dense tokens $\mathbf{X}_i \in \mathbb{R}^{256 \times D}$. To encode heterogeneous spatial and temporal context, we augment these tokens with three physical priors:
\begin{equation}
    \overline{\mathbf{X}}_i = \mathbf{X}_i + \mathbf{E}_{\mathrm{region}} + \mathbf{E}_{\mathrm{role}} + \mathbf{E}_{\mathrm{time}}(\Delta_i).
\end{equation}
Here, $\mathbf{E}_{\mathrm{region}}$ distinguishes the foreground target from the background, $\mathbf{E}_{\mathrm{role}}$ identifies the memory role (long- vs. short-term), and $\mathbf{E}_{\mathrm{time}}(\cdot)$ encodes logarithmic relative chronological distance.

Learned memory queries $\mathbf{Q}_m \in \mathbb{R}^{8 \times D}$ then compress each $\overline{\mathbf{X}}_i$ via a shared two-layer resampler (Fig.~\ref{fig:memencoder}, left). Applying self-attention among $\mathbf{Q}_m$, followed by cross-attention to $\overline{\mathbf{X}}_i$ and an FFN~\cite{vaswani2017attention}, this architecture consolidates the dense history into a compact representation $\mathbf{E}_i \in \mathbb{R}^{8 \times D}$ for subsequent temporal fusion.

\noindent\textbf{Current-Conditioned Slot Retrieval.}
To select relevant historical evidence, we construct memory queries from the current visual state $\mathbf{V}_s$ and the valid target description tokens $\mathbf{T}$ (excluding instruction templates). Specifically, eight learned queries $\mathbf{Q}_0 \in \mathbb{R}^{8\times D}$ first read the current-image tokens $\mathbf{V}_s$ via standard cross-attention, with $\mathbf{Q}_0$ acting as queries and $\mathbf{V}_s$ providing both keys and values, followed by a residual connection to yield the visually updated queries $\mathbf{Q}_{\mathrm{vis}}$.

The language tokens are mean-pooled, normalized, and projected into a vector $\mathbf{l} = W_\ell\operatorname{LN}(\operatorname{Mean}(\mathbf{T})) + \mathbf{b}_\ell \in \mathbb{R}^D$. We broadcast this vector across the eight queries and inject it through a gated residual:
\begin{equation}
    \mathbf{Q}_s = \operatorname{LN}\left(\mathbf{Q}_{\mathrm{vis}} + \gamma\,\mathbf{1}_8\mathbf{l}^\top\right),
\end{equation}
where $\gamma$ is a learned sigmoid gate initialized to $0.1$. This gated residual prevents outdated language prompts from overwhelming the current visual state, acting instead as a soft modulating signal for coarse-grained semantic guidance. The language update is zero when the target description is omitted.

Using the language-modulated queries $\mathbf{Q}_s$, we independently read each compressed memory slot $\mathbf{E}_i$ via shared cross-attention, with $\mathbf{Q}_s$ as queries and $\mathbf{E}_i$ as keys and values, followed by an FFN~\cite{vaswani2017attention} to yield slot-wise readouts $\mathbf{R}_i$. Notably, omitting the query residual prevents the current visual state from contaminating historical evidence before temporal fusion, ensuring $\mathbf{R}_i$ dynamically adapts to visual contexts under language guidance.

\definecolor{bestblue}{RGB}{182,211,245}
\definecolor{secondblue}{RGB}{232,241,252}

\newcommand{\best}[1]{\cellcolor{bestblue}\textbf{#1}}
\newcommand{\second}[1]{\cellcolor{secondblue}#1}

\begin{table*}[!ht]
\centering

\caption{\textbf{Comparison on four language-guided tracking benchmarks.}
For comparison models with publicly available code, we report results reproduced using their official implementations.
Tracking accuracy is evaluated on a single NVIDIA RTX 5090,
with results reported in \% ($\uparrow$).
Inference speed (FPS) is measured on LaSOT using a single
NVIDIA H100 or RTX 5090 GPU, respectively.
Best and second-best results are highlighted in dark blue
and light blue, respectively.}

\label{tab:benchmark_comparison}
\vspace{-2mm} 
\begingroup
\footnotesize
\setlength{\tabcolsep}{0.30em}
\renewcommand{\arraystretch}{1.0}

\begin{tabularx}{\textwidth}{@{}cll*{10}{>{\centering\arraybackslash}X}@{}}
\toprule
&
\multirow{2}{*}{\textbf{Method}}
& \multirow{2}{*}{\textbf{Source}}
& \multicolumn{2}{c}{\textbf{TNL2K}}
& \multicolumn{2}{c}{\textbf{LaSOT}}
& \multicolumn{2}{c}{\textbf{OTB99-Lang}}
& \multicolumn{2}{c}{\textbf{TNLLT}}
& \multicolumn{2}{c}{\textbf{FPS$\uparrow$}} \\
\cmidrule(lr){4-5}
\cmidrule(lr){6-7}
\cmidrule(lr){8-9}
\cmidrule(lr){10-11}
\cmidrule(lr){12-13}
& & 
& AUC$\uparrow$ & P$\uparrow$
& AUC$\uparrow$ & P$\uparrow$
& AUC$\uparrow$ & P$\uparrow$
& AUC$\uparrow$ & P$\uparrow$
& H100 & 5090 \\
\midrule

\addlinespace[2pt]
\multirow{10}{*}{%
\rotatebox[origin=c]{90}{%
\scriptsize\itshape
\shortstack[c]{Non-MLLM-based}}}
& JointNLT~\cite{Zhou_2023_CVPR}& CVPR2023
& 54.70 & 54.93 & 57.34 & 59.17 & 58.44 & 76.54 & 49.51 & 52.95 & 46.51 & 29.54 \\
& UVLTrack-B~\cite{ma2024unifying} & AAAI2024
& 54.82 & 56.61 & 57.30 & 60.21 & 60.97 & 77.06 & 48.46 & 53.27 & 68.42 & \second{47.74} \\
& UVLTrack-L~\cite{ma2024unifying} & AAAI2024
& 58.28 & 60.98 & 60.09 & 63.75 & 64.24 & 82.77 & 54.30 & 59.92 & 37.78 & 22.87 \\
& QueryNLT~\cite{Shao_2024_CVPR} & CVPR2024
& 53.30 & 53.00 & 54.20 & 55.00 & 61.20 & 81.00 & -- & -- & -- & -- \\
& MambaVLT~\cite{liu2025mambavlt} & CVPR2025
& 58.40 & 58.90 & 55.80 & 57.20 & 58.90 & 79.20 & -- & -- & -- & -- \\
& SAVLT-B~\cite{11284903} & TIP2025
& 54.78 & 57.00 & 61.53 & 65.65 & 57.01 & 75.33 & 52.35 & 58.12 & 56.95 & 34.80 \\
& SAVLT-L~\cite{11284903} & TIP2025
& \best{59.59} & \best{63.74} & \second{62.00} & \second{66.66} & 53.40 & 73.61 & \second{55.64} & \second{61.66} & 27.56 & 22.20 \\
& UniSOT-L~\cite{ma2025unisot} & TPAMI2026
& 56.40 & 57.50 & 59.60 & 63.90 & 63.50 & 83.20 & -- & -- & -- & -- \\
& SVLTrack-L384~\cite{zheng2026learning} & CVPR2026
& 43.90 & 44.20 & 53.90 & 53.90 & \best{66.70} & \best{89.30} & -- & -- & -- & -- \\
& MVLM~\cite{Park_2026_CVPR} & CVPR2026
& 57.80 & 60.90 & 60.70 & 65.50 & 60.70 & 84.30 & 51.93 & 57.41 & \second{72.57} & 46.19 \\
\midrule

\addlinespace[2pt]
\multirow{5}{*}{%
\rotatebox[origin=c]{90}{%
\scriptsize\itshape
\shortstack[c]{MLLM-based}}}
& Elysium~\cite{wang2024elysium} & ECCV2024
& 39.52 & 35.70 & 42.04 & 38.58 & 50.34 & 66.40 & 43.64 & 39.68 & 3.12 & 1.73 \\
& LocateAnything~\cite{wang2026locateanything} & ECCV2026
& 51.12 & 51.66 & 55.68 & 56.09 & 56.72 & 76.25 & 53.68 & 59.60 & 2.91 & 2.12 \\
& SAM3.1~\cite{carion2026sam} & ICLR2026
& 27.36 & 27.79 & 42.13 & 42.31 & 43.07 & 58.52 & 40.43 & 45.39 & 14.21 & 7.06 \\
& Qwen3.5 & --
& 45.12 & 41.98 & 52.03 & 53.13 & 51.50 & 74.79 & -- & -- & 0.57 & 0.40 \\
& R1-Track~\cite{wang2025r1} & --
& 42.58 & 39.84 & 51.23 & 51.22 & 57.84 & 78.80 & 40.78 & 42.51 & 2.58 & 1.92 \\
\midrule

& \textbf{Ours} & \textbf{This work}
& \second{58.80} & \second{63.19} & \best{63.71} & \best{68.46} & \second{65.87} & \second{87.17} & \best{56.74} & \best{67.50} & \best{147.32} & \best{97.37} \\
\bottomrule

\end{tabularx}

\endgroup
\end{table*}


\noindent\textbf{Confidence-Biased Temporal Attention.}
Since historical observations remain imperfect, we concatenate the retrieved features into $\mathbf{R} \in \mathbb{R}^{48\times D}$ and introduce tracking confidences as a soft reliability prior. Let $S_{ij} = \mathbf{q}_i^\top\mathbf{k}_j / \sqrt{d_h}$ be the standard content similarity. We formulate the confidence-biased temporal attention as:
\begin{equation}
    A_{ij} = \operatorname{softmax}_{j\in\mathcal{J}}\bigl(S_{ij} + \alpha\log\bar{c}_j\bigr) \propto \exp(S_{ij}) \cdot \bar{c}_j^\alpha,
    \label{eq:confidence_temporal_attention}
\end{equation}
where $\mathcal{J}$ denotes valid token positions, $\bar{c}_j = \max(c_j, \epsilon)$ is the slot confidence, and we set $\alpha=1$. This scales the unnormalized attention mass by $\bar{c}_j^\alpha$. Consequently, for equal content similarity, attention weights are distributed strictly proportional to historical reliability. With the anchor prior fixed at $0.9$ and invalid slots masked, the attention update is combined with a confidence-modulated residual and an FFN to yield the fully fused memory tokens $\mathbf{H}_s \in \mathbb{R}^{48\times D}$.


%% file: sec/4_experiments.tex
\definecolor{bestblue}{RGB}{182,211,245}
\definecolor{secondblue}{RGB}{232,241,252}

\begin{figure*}[!t]
    \centering
    \includegraphics[
        width=1\linewidth,
    ]{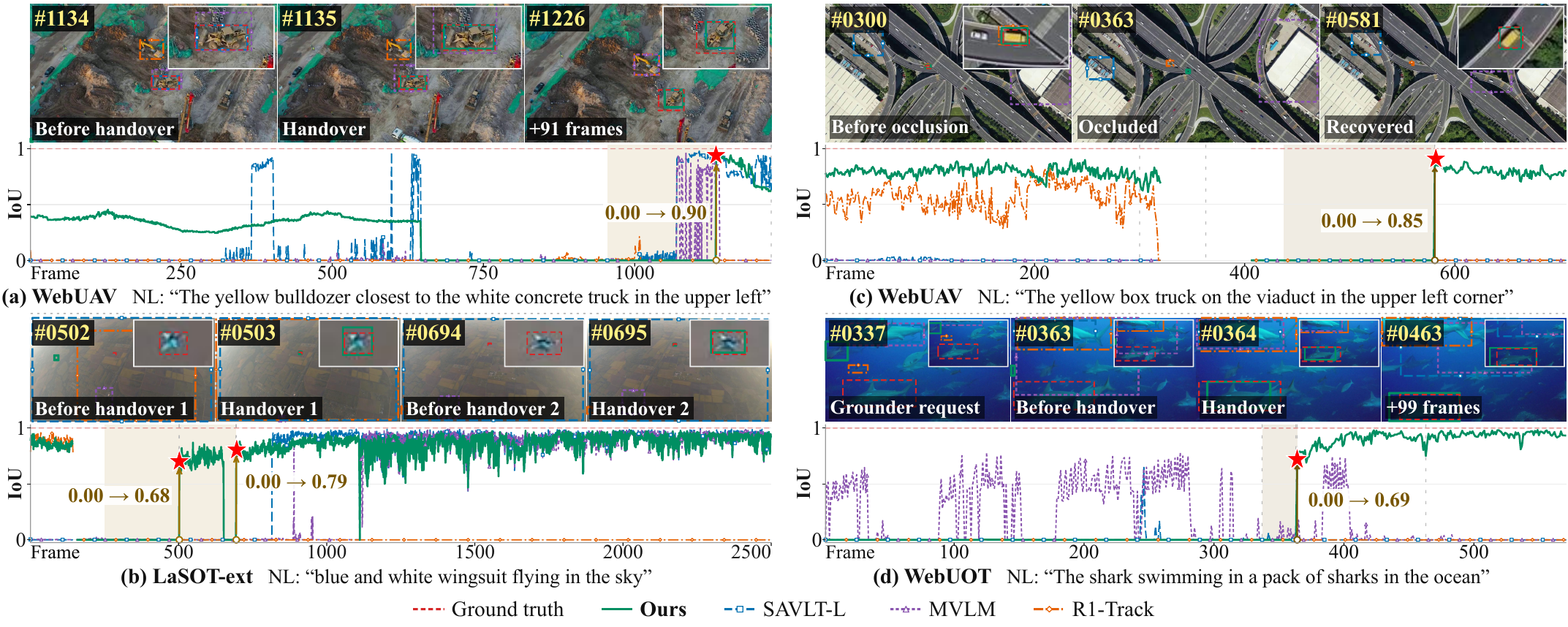}

\caption{\textbf{Qualitative comparison across trackers and target recovery.}
Shaded regions indicate catch-up intervals, while
red stars (\textcolor{red}{$\bigstar$}) mark successful
takeovers and target recovery.}

    \label{fig:qualitative_comparison}
    \vspace{-3mm}
\end{figure*}

\section{Experiments}
\label{sec:experiments}

\subsection{Implementation Details and Evaluation Setup}

\noindent\textbf{Implementation Details.} 
The Semantic Grounder is trained on 16 NVIDIA H100 GPUs via a two-stage optimization. Stage 1 aligns the Context-Aware Memory Encoder, Late Memory Bridge, and auxiliary heads, while Stage 2 jointly fine-tunes these components alongside the Qwen2.5-3B backbone from LocateAnything weights. The Local Tracker (DINOv2 ViT-L/14~\cite{oquab2023dinov2}) and its tracking heads are optimized via BCE~\cite{bishop2006pattern} and GIoU~\cite{Rezatofighi_2019_CVPR} losses. Tracker training uses data from VastTrack~\cite{peng2024vasttrack}, LaSOT~\cite{Fan_2019_CVPR}, TNL2K~\cite{Wang_2021_CVPR}, and TNLLT~\cite{wang2025reasoningtrack}. The grounder utilizes a 4M-sample corpus covering identical tracking datasets alongside RefCOCO/+/g~\cite{kazemzadeh2014referitgame,yu2016modeling, Mao_2016_CVPR}. Memory banks are precomputed offline via the Local Tracker using exclusively preceding frames. We jointly optimize the grounder across four tasks: language-only grounding, memory-assisted grounding, memory-only localization, and target-absence detection. Detailed hyperparameters and training recipe are deferred to the Appendix~\Cref{sec:supp_implementation}.

\begin{table*}[!t]
\centering
\caption{\textbf{Zero-shot tracking performance on three benchmarks.}
Results are reported in \% ($\uparrow$).}
\label{tab:zero_shot_comparison}
\vspace{-2mm}
\begingroup
\small
\setlength{\tabcolsep}{0.5em}
\renewcommand{\arraystretch}{0.95}
\resizebox{\linewidth}{!}{%
\begin{tabular}{@{}lc*{10}{c}@{}}
\toprule[1.1pt]
\multirow{2}{*}{\textbf{Dataset}}
& \multirow{2}{*}{\textbf{Metric}}
& \multicolumn{10}{c}{\textbf{Method}} \\
\cmidrule(lr){3-12}
&
& \textbf{UVLTrack-L}
& \textbf{SAVLT-B}
& \textbf{SAVLT-L}
& \textbf{MVLM}
& \textbf{JointNLT}
& \textbf{Elysium}
& \textbf{LocateAnything}
& \textbf{SAM3.1}
& \textbf{R1-Track}
& \textbf{Ours} \\
\midrule[0.6pt]
\multirow{2}{*}{\textbf{LaSOT-ext}}
& AUC$\uparrow$
& 32.37 & 34.89 & 37.12 & 32.73 & 35.19 & 25.39
& \second{39.79} & 30.68 & 34.40 & \best{43.73} \\
& P$\uparrow$
& 32.97 & 36.59 & 38.37 & 33.36 & 36.20 & 22.58
& \second{46.74} & 31.29 & 36.54 & \best{47.38} \\
\midrule[0.45pt]
\multirow{2}{*}{\textbf{WebUOT}}
& AUC$\uparrow$
& 33.79 & 37.91 & 42.33 & 37.43 & 34.41 & 32.30
& \best{46.15} & 32.91 & 35.43 & \second{46.09} \\
& P$\uparrow$
& 28.30 & 32.56 & 39.77 & 30.59 & 26.53 & 22.60
& \second{44.25} & 31.89 & 28.69 & \best{44.83} \\
\midrule[0.45pt]
\multirow{2}{*}{\textbf{WebUAV}}
& AUC$\uparrow$
& 17.65 & 17.44 & 21.66 & 16.00 & 17.27 & 16.49
& \second{31.82} & 14.88 & 26.38 & \best{37.32} \\
& P$\uparrow$
& 20.32 & 18.08 & 23.79 & 17.05 & 19.01 & 18.79
& \second{39.16} & 20.23 & 32.29 & \best{46.90} \\
\bottomrule[1.1pt]
\end{tabular}%
}
\endgroup
\vspace{-2mm}
\end{table*}

\noindent\textbf{Evaluation Setup.}
Evaluations are conducted under language-only initialization
without ground-truth boxes. We compare CatchAnything against
specialized trackers~\cite{Zhou_2023_CVPR,ma2024unifying,
Shao_2024_CVPR,liu2025mambavlt,11284903,ma2025unisot,
zheng2026learning,Park_2026_CVPR}
and MLLM-based models~\cite{wang2024elysium,
wang2026locateanything,carion2026sam,wang2025r1}.
We evaluate on seven benchmarks, including four standard Vision-language tracking benchmarks (NL-only)~\cite{Wang_2021_CVPR,
Fan_2019_CVPR,Li_2017_CVPR,wang2025reasoningtrack}
and three zero-shot generalization benchmarks
~\cite{Fan_2019_CVPR,zhang2024webuot,zhang2022webuav}.
Following standard protocols~\cite{7001050},
we report success AUC, precision (P),
and FPS.

\subsection{Comparison with the State-of-the-Art}
\label{sec:sota_comparison}

\noindent\textbf{Performance on Standard Benchmarks.}
As shown in \Cref{tab:benchmark_comparison}, CatchAnything achieves state-of-the-art accuracy and high inference speed. On LaSOT and TNLLT, it reaches 63.71\% and 56.74\% AUC, respectively. Notably, despite not being trained on OTB99-Lang, it secures the second-best performance, demonstrating strong generalization. MLLM-based methods such as LocateAnything~\cite{wang2026locateanything} and R1-Track~\cite{wang2025r1} provide semantic reasoning but operate below 5 FPS. Specialized non-MLLM trackers like MVLM~\cite{Park_2026_CVPR} and SAVLT-L~\cite{11284903} run efficiently between 20 and 46 FPS on an RTX 5090 but show lower accuracy on long sequences. CatchAnything resolves this trade-off. It outperforms SAVLT-L by 1.71\% on LaSOT while running over four times faster at 97.37 FPS. This confirms that asynchronous grounding integrates semantic guidance without bottlenecking continuous local tracking.

\noindent\textbf{Zero-Shot Generalization.}
We evaluate out-of-distribution robustness on LaSOT-ext, WebUOT, and WebUAV in \Cref{tab:zero_shot_comparison}. Non-MLLM trackers degrade substantially on these out-of-distribution benchmarks. For instance, SAVLT-L achieves 21.66\% AUC on WebUAV. MLLM-based baselines retain zero-shot capability, yet CatchAnything surpasses them by explicitly modeling historical temporal priors on most metrics. It outperforms its base model LocateAnything by 3.94\% on LaSOT-ext and 5.50\% on WebUAV. This indicates that our memory-guided architecture improves instance-aware spatiotemporal consistency while maintaining the open-vocabulary generalizability of the foundation model.

\subsection{Qualitative Analysis}

Fig.~\ref{fig:qualitative_comparison} demonstrates CatchAnything's robust recovery through sparse semantic intervention. In WebUAV (Fig.~\ref{fig:qualitative_comparison}a), our method recovers from distractor-induced drift at frame 1135 (improving IoU from 0.00 to 0.90). In LaSOT-ext (Fig.~\ref{fig:qualitative_comparison}b), two semantic handovers at frames 503 and 695 restore IoU to 0.68 and 0.79 despite severe appearance variations. Fig.~\ref{fig:qualitative_comparison}c further shows successful reacquisition after prolonged occlusion (restoring IoU from 0.00 to 0.85). Notably, in WebUOT (Fig.~\ref{fig:qualitative_comparison}d), a Grounder request at frame 337 leads to an asynchronous handover at frame 364 (raising IoU from 0.00 to 0.69), followed by 99 frames of stable tracking. These results highlight effective target recovery and temporal continuity under sparse, delayed semantic guidance.


\subsection{Ablation Study}
\label{sec:ablation}

\noindent\textbf{Study on the Memory Bank.} To evaluate memory construction, we report Memory IoU, Grounding IoU (Grd. IoU), and Appearance Diversity (Div.). Div. computes the mean cosine distance among L2-normalized DINOv2 features of valid historical memory crops (IoU $> 0.5$). 

As shown in \Cref{tab:memory_bank_ablation},
memory-free grounding achieves only 53.33\% AUC on
TNL2K, even below the initialization-only baseline
(56.02\%; \Cref{tab:async_ablation}).
This 2.69-point drop suggests that repeated semantic
grounding without identity memory can harm tracking
rather than recover the target.
Long-term-only memory achieves the highest memory IoU
(0.78), whereas FIFO provides limited appearance
diversity (0.20).
Our hierarchical bank better balances reliability
and diversity, achieving the highest grounding IoU
(0.72) and tracking AUC (58.80\% on TNL2K and
43.73\% on LaSOT-ext). Even without language after initialization, our method
maintains 0.67 grounding IoU and nearly unchanged
TNL2K accuracy (58.68\% vs. 58.80\%),
highlighting the identity information retained in
visual memory. Meanwhile, the larger gain from language
on LaSOT-ext suggests that semantic cues
remain complementary under domain shifts.

\begin{table}[t]
\centering
\caption{\textbf{Ablation study of the memory bank.}
Mem. IoU, Div., and Grd. IoU denote memory quality,
feature diversity, and grounding accuracy, respectively.}
\label{tab:memory_bank_ablation}
\vspace{-2mm}
\begingroup
\scriptsize
\setlength{\tabcolsep}{4pt}
\renewcommand{\arraystretch}{1.0}

\resizebox{\columnwidth}{!}{%
\begin{tabular}{@{}lcccccc@{}}
\toprule[1.1pt]
\textbf{Setting}
& \textbf{Lang.}
& \shortstack{\textbf{Mem.}\\\textbf{IoU}$\uparrow$}
& \textbf{Div.}$\uparrow$
& \shortstack{\textbf{Grd.}\\\textbf{IoU}$\uparrow$}
& \shortstack{\textbf{TNL2K}\\\textbf{AUC}$\uparrow$}
& \shortstack{\textbf{LaSOT-ext}\\\textbf{AUC}$\uparrow$} \\
\midrule[0.6pt]
No Memory
& $\checkmark$ & -- & -- & 0.69 & 53.33 & 36.58 \\
Only Long
& $\checkmark$ & \best{0.78} & \second{0.25}
& \second{0.71} & 58.40 & \second{42.77} \\
FIFO
& $\checkmark$ & 0.69 & 0.20
& 0.68 & \second{58.46} & 42.52 \\
Ours
& $\checkmark$ & \second{0.75} & \best{0.29}
& \best{0.72} & \best{58.80} & \best{43.73} \\
\midrule[0.6pt]
Only Long
& $\times$ & \best{0.78} & \second{0.25}
& 0.63 & \second{58.63} & \best{42.54} \\
FIFO
& $\times$ & 0.69 & 0.20
& \second{0.64} & 58.34 & 42.30 \\
Ours
& $\times$ & \second{0.75} & \best{0.29}
& \best{0.67} & \best{58.68} & \second{42.37} \\
\bottomrule[1.1pt]
\end{tabular}%
}
\endgroup
\vspace{-3mm}
\end{table}

\noindent\textbf{Study on Asynchronous Collaboration.}
As shown in \Cref{tab:async_ablation}, the
initialization-only baseline (\#1) achieves
60.57\% and 56.02\% AUC on LaSOT and TNL2K.
Introducing synchronous grounding (\#2) improves
accuracy but incurs severe tail latency
(294.69\,ms P99).
Adding confidence-gated takeover (\#3) further
improves AUC by 0.97 and 1.46 points,
demonstrating the benefit of selective correction.
Switching to asynchronous execution (\#4)
increases throughput from 82.01 to 118.50 FPS
and reduces P99 latency from 283.11 to 15.68\,ms.
However, LaSOT AUC drops by 2.39 points
without temporal alignment.
Introducing sparse catch-up in our full system
recovers 2.72 and 0.53 AUC points on LaSOT
and TNL2K, respectively, at the cost of
additional replay overhead.
Moreover, compared with the un-gated variant (\#5),
confidence gating improves AUC by 2.74 and 1.04 points,
preventing unnecessary semantic takeovers.
Overall, our full system matches synchronous gated grounding (\#3) in accuracy while cutting P99 latency by 12.82$\times$ and raising throughput.

\begin{table}[t]
\centering
\caption{\textbf{Ablation study of asynchronous collaboration.}
AUC$_{\mathrm{L}}$ and AUC$_{\mathrm{T}}$ denote
LaSOT and TNL2K results (\%), respectively.
FPS and P99 latency (ms) are measured on NVIDIA RTX 5090.
Grounder denotes semantic grounding beyond initialization.}
\label{tab:async_ablation}
\vspace{-2mm}
\begingroup
\footnotesize
\setlength{\tabcolsep}{2pt}
\renewcommand{\arraystretch}{1.0}
\resizebox{\columnwidth}{!}{%
\begin{tabular}{@{}lcccccccc@{}}
\toprule[1.1pt]
\textbf{ID}
& \textbf{Grounder}
& \textbf{Async}
& \textbf{Catch-up}
& \textbf{Gate}
& \textbf{AUC}$_{\mathrm{L}}\uparrow$
& \textbf{AUC}$_{\mathrm{T}}\uparrow$
& \textbf{FPS}$\uparrow$
& \textbf{P99}$\downarrow$ \\
\midrule[0.6pt]
\#1
& $\times$ & $\times$ & $\times$ & $\times$
& 60.57 & 56.02
& \best{144.24} & \best{11.29} \\
\#2
& $\checkmark$ & $\times$ & $\times$ & $\times$
& 62.41 & 56.91
& 80.38 & 294.69 \\
\#3
& $\checkmark$ & $\times$ & $\times$ & $\checkmark$
& \second{63.38} & \second{58.37}
& 82.01 & 283.11 \\
\#4
& $\checkmark$ & $\checkmark$ & $\times$ & $\checkmark$
& 60.99 & 58.27
& \second{118.50} & \second{15.68} \\
\#5
& $\checkmark$ & $\checkmark$ & $\checkmark$ & $\times$
& 60.97 & 57.76
& 99.40 & 19.27 \\
\midrule[0.6pt]
\textbf{Ours}
& $\checkmark$ & $\checkmark$ & $\checkmark$ & $\checkmark$
& \best{63.71} & \best{58.80}
& 97.37 & 22.08 \\
\bottomrule[1.1pt]
\end{tabular}%
}
\endgroup
\vspace{-3mm}
\end{table}


\noindent\textbf{Study on Memory Encoding.} 
To evaluate compression strategies, we independently retrained all variants specifically for TNL2K and LaSOT. As detailed in \Cref{tab:memory_encoder_ablation}, compared to direct concatenation (1536 tokens), our approach (48 tokens) accelerates inference while enhancing localization accuracy (67.73\% IoU). It also surpasses a standard Resampler (62.90\% vs. 61.49\% LaSOT AUC), suggesting that our design effectively preserves critical spatiotemporal semantics rather than naively discarding tokens. Crucially, integrating the Late Bridge and confidence bias introduces minimal computational overhead, maintaining a steady 6.90 FPS. Ablations on TNL2K and LaSOT confirm that omitting either the Late Bridge or the confidence bias consistently degrades tracking accuracy. Combining all proposed components yields the optimal configuration, achieving the highest AUC (59.40\% on TNL2K) and the lowest grounding failure rate while preserving high-speed efficiency.

\begin{table}[!t]
\centering
\caption{\textbf{Ablation study of memory encoding.} All methods are retrained using identical training sets and configurations in TNL2K and LaSOT. IoU and Fail denote mean IoU and the percentage of predictions with Grounder IoU $<0.3$ on LaSOT, respectively.}
\label{tab:memory_encoder_ablation}
\vspace{-2mm}
\begingroup
\small
\setlength{\tabcolsep}{2.5pt}
\renewcommand{\arraystretch}{1.0}

\resizebox{\columnwidth}{!}{%
\begin{tabular}{@{}lcccccccc@{}}
\toprule[1.1pt]
\textbf{Method}
& \shortstack{\textbf{Late}\\\textbf{Bridge}}
& \shortstack{\textbf{Conf.}\\\textbf{Bias}}
& \shortstack{\textbf{Mem.}\\\textbf{Token}}
& \shortstack{\textbf{IoU}\\$\uparrow$}
& \shortstack{\textbf{Fail}\\$\downarrow$}
& \shortstack{\textbf{TNL2K}\\\textbf{AUC}$\uparrow$}
& \shortstack{\textbf{LaSOT}\\\textbf{AUC}$\uparrow$}
& \shortstack{\textbf{MLLM}\\\textbf{FPS}$\uparrow$} \\
\midrule[0.6pt]

Concat
& $\checkmark$ & -- & 1536
& 66.91 & 21.96
& \second{59.18} & 61.89 & 5.69 \\

Pooling
& $\checkmark$ & -- & 48
& 66.02 & 21.68
& 57.92 & 62.00 & 6.98 \\

Resampler
& $\checkmark$ & -- & 48
& 65.24 & 23.21
& 58.64 & 61.49 & 6.90 \\

\midrule[0.45pt]

Ours
& $\times$ & $\checkmark$ & 48
& 66.39 & 21.49
& 59.13 & 62.69 & 6.89 \\

Ours
& $\checkmark$ & $\times$ & 48
& \second{67.26} & \second{20.69}
& 59.08 & \second{62.81} & 6.85 \\

\textbf{Ours}
& $\checkmark$ & $\checkmark$ & 48
& \best{67.73} & \best{20.06}
& \best{59.40} & \best{62.90} & 6.90 \\

\bottomrule[1.1pt]
\end{tabular}%
}

\endgroup
\vspace{-2mm}
\end{table}


\begin{table}[!t]
\centering
\caption{\textbf{Accuracy and efficiency comparison on LaSOT.}
AUC is reported in \%, P99 denotes the 99th-percentile per-frame latency
(ms) on RTX 5090.}
\label{tab:efficiency_comparison}
\vspace{-2mm}
\begingroup
\footnotesize
\setlength{\tabcolsep}{3pt}
\renewcommand{\arraystretch}{1.00}
\resizebox{\columnwidth}{!}{%
\begin{tabular}{@{}lccccc@{}}
\toprule[1.1pt]
\textbf{Method}
& \textbf{AUC}$\uparrow$
& \textbf{Params(B)}
& \textbf{P99}$\downarrow$
& \textbf{FPS (H100)}$\uparrow$
& \textbf{FPS (5090)}$\uparrow$ \\
\midrule[0.6pt]
SAVLT-L~\cite{11284903}
& 62.00 & 0.45 & 63.69
& 27.56 & 22.20 \\
UVLTrack-B~\cite{ma2024unifying}
& 57.30 & 0.17 & 40.20
& 68.42 & 47.74 \\
LocateAnything~\cite{wang2026locateanything}
& 55.68 & 3.52 & 752.77
& 2.91 & 2.12 \\
\midrule[0.6pt]
\textbf{Ours}
& \best{63.71} & 4.15 (7.47\%)
& \second{22.08}
& \second{147.32} & \second{97.37} \\
\textbf{Ours(Accelerate)}
& \second{63.60} & 4.15 (7.47\%)
& \best{12.57}
& \best{207.05} & \best{174.07} \\
\bottomrule[1.1pt]
\end{tabular}%
}
\endgroup
\vspace{-2mm}
\end{table}


\subsection{Runtime Efficiency and Latency}
\label{sec:complexity}

As shown in \Cref{tab:efficiency_comparison}, CatchAnything achieves 63.71\% AUC on LaSOT with efficient inference performance.
Despite 4.15B total parameters, sparse activation restricts the high-frequency local tracker to only 0.31B (7.47\%), circumventing typical MLLM latency. 
Compared with SAVLT-L, our method achieves 5.35$\times$
higher throughput on an H100, while reducing P99 per-frame
latency from 63.69\,ms to 22.08\,ms on an RTX 5090.
This advantage persists across diverse hardware paradigms, from the H100 (Hopper architecture) to the RTX 5090 (Blackwell architecture). To alleviate single-GPU resource contention, we introduce
a dual-GPU TensorRT variant that isolates the 3B Semantic
Grounder from local tracking, achieving 207.05 FPS.
Remarkably, this acceleration incurs only a 0.11
percentage-point AUC drop, demonstrating the framework's
scalability in improving throughput while preserving
tracking accuracy.

%% file: sec/5_conclusion.tex
\section{Conclusion}

We present CatchAnything, addressing the fundamental conflict between open-world semantic understanding and high-frequency visual localization. To tackle instance discontinuity, our Hierarchical Memory Bank and CAME compress visual history into 48 tokens for efficient MLLM guidance. Concurrently, our asynchronous catch-up mechanism resolves temporal discontinuity without blocking local tracking. CatchAnything achieves a state-of-the-art balance of accuracy, zero-shot generalization, and efficiency for next-generation memory-guided tracking.


%% file: sec/llm_statement.tex
\section*{LLM Usage Statement}

The authors confirm that the core research ideas, experimental design, data analysis, and visual materials are entirely original. We utilized OpenAI's ChatGPT and Anthropic's Claude Code strictly as assistive tools. Specifically, they were employed to refine the clarity and academic tone of author-produced text, and to assist in reviewing and optimizing our original code implementation. The authors have thoroughly reviewed and verified all final outputs, and take full responsibility for the content, ensuring that the use of these tools did not compromise the scientific integrity of this work.